\documentclass[conference]{IEEEtran}
\IEEEoverridecommandlockouts

\usepackage[T1]{fontenc}
\usepackage{amsmath,amssymb,amsfonts}
\usepackage{bm}
\usepackage{booktabs}
\usepackage{array}
\usepackage{tabularx}
\usepackage{graphicx}
\usepackage[table]{xcolor}
\usepackage{cite}
\usepackage{url}
\usepackage{balance}
\usepackage{hyperref}

\newcolumntype{Y}{>{\centering\arraybackslash}X}

\graphicspath{{figures/}}
\hypersetup{
  pdftitle={MoDE: An Interpretable Multimodal Dynamic Emulator for Hashimoto Thyroiditis Diagnosis},
  pdfauthor={YanXiang Chen and JinYu Wang},
  pdfsubject={Longitudinal multimodal diagnosis and clinical-marker reconstruction},
  pdfkeywords={Hashimoto thyroiditis, longitudinal disease progression, neural ordinary differential equations, mixture of experts, explainable artificial intelligence}
}

\newcommand{\ours}{MoDE}
\newcommand{\R}{\mathbb{R}}
\newcommand{\best}[1]{\textbf{#1}}
\newcommand{\second}[1]{\textit{#1}}

\begin{document}

\title{\ours: An Interpretable Multimodal Dynamic Emulator for Hashimoto Thyroiditis Diagnosis}

\author{
\IEEEauthorblockN{YanXiang Chen\textsuperscript{1,\dag,*},
JinYu Wang\textsuperscript{2,\dag}}
\IEEEauthorblockA{\textsuperscript{1}Sun Yat-Sen University\\
\textsuperscript{2}Fudan University\\
Email: YanXiang-Chen@outlook.com}
\thanks{\textsuperscript{\dag}Equal contribution. \textsuperscript{*}Corresponding author: YanXiang Chen.}
\thanks{This work involved human subjects and was conducted with institutional review approval.}}

\maketitle

\begin{abstract}
Hashimoto thyroiditis, a prevalent and heterogeneous autoimmune disorder, presents significant clinical challenges because patient records are sparse and visits are irregular. Existing models predominantly rely on imputation that ignores uncertainty and are constrained to discrete point-wise predictions, failing to capture continuous, interpretable disease dynamics. We propose MoDE, an interpretable framework that unifies diagnosis with continuous dynamic reconstruction to predict current disease status from irregular longitudinal histories. Its Dynamic Emulator uses an ordinary differential equation decoder to derive clinically interpretable risk curves and modality-level feature attributions. On an internal Hashimoto thyroiditis dataset, MoDE achieved an area under the receiver operating characteristic curve of 0.947 for classification and a mean absolute reconstruction error of 0.202, outperforming state-of-the-art baselines. Validation on the Alzheimer's Disease Neuroimaging Initiative cohort further demonstrates cross-disease generalization. Code will be released upon publication.


\end{abstract}


\section{Introduction}
Hashimoto Thyroiditis (HT) is a common autoimmune endocrine disease and a leading cause of hypothyroidism. Its course is slow and heterogeneous, while delayed recognition may lead to persistent symptoms and long-term treatment. Diagnosis combines thyroid hormones, thyroid peroxidase antibody (TPOAb), thyroglobulin antibody (TgAb), and structural ultrasound findings \cite{ralli2020hashimotos,caturegli2014hashimoto}. These signals may become informative at different visits: biochemical values can remain borderline while ultrasound damage progresses. HT diagnosis is therefore both a multimodal recognition and sparse longitudinal reasoning problem.

\begin{figure}
    \centering
    \includegraphics[width=1\linewidth]{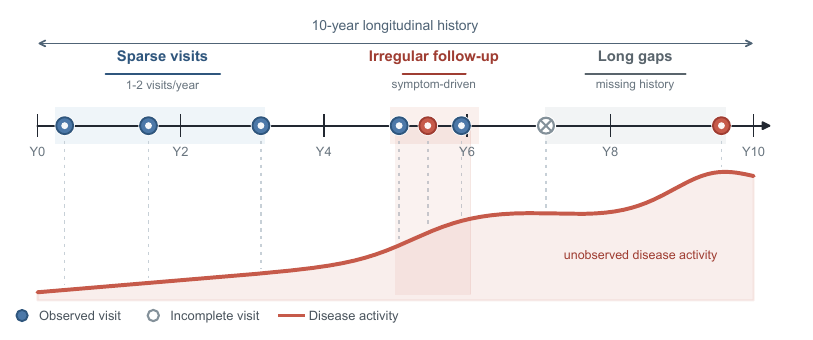}
    \caption{Motivation of sparse and irregular HT follow-up. HT records may span a long clinical horizon but contain only sparse, irregular, and incomplete visits, while disease activity evolves continuously between observed snapshots.}
    \label{fig:motivation}
\end{figure}

As Fig.~\ref{fig:motivation} illustrates, HT records may span years but contain few irregular visits, missing markers, and intermittent ultrasound. Follow-up often becomes denser during deterioration and sparse again after stabilization. Serum tests reflect immune and endocrine status, whereas ultrasound captures structural damage; either modality alone can be misleading. Beyond a current label, clinicians need to identify acceleration, stabilization, and critical windows that warrant closer follow-up.

Longitudinal multimodal models improve prediction under missing and irregular observations \cite{Che_AUnified_MICCAI2024,Xu_Temporal_MICCAI2024,SusTob_AHolistic_MICCAI2025}, but mainly target discrete endpoints and do not explicitly calibrate observed versus imputed evidence. Existing fusion methods \cite{MaDin_Longitudinal_MICCAI2025,Chen_2025_CVPR,Sun_LOMIAT_MICCAI2024} are largely static, while ODE trajectory models \cite{cho2025conditional,liu2025imageflownetforecastingmultiscaleimagelevel} often use one global field that can over-smooth heterogeneous progression.

We propose \ours, which couples reliability-aware multimodal encoding with patient-specific continuous dynamics. A three-stream encoder with Confidence-Aware Attention (CAA) distinguishes observed and imputed evidence; a FiLM-modulated MoE-ODE reconstructs measured TSH, TPOAb, TgAb, FT3, and FT4 trajectories; and a Dynamic Emulator derives risk, severity, and attribution outputs from the learned field.

Our contributions are summarized as follows.
\begin{itemize}
    \item We introduce a confidence-aware three-channel multimodal encoder for irregular HT records, explicitly separating observed measurements from median-filled values through learnable confidence priors.
    \item We formulate mask-weighted clinical-marker trajectory reconstruction with a patient-wise modulated MoE-ODE decoder, enabling continuous disease dynamics and clinically interpretable outputs, including risk trajectory, severity index, and modality attribution.
    \item We validate \ours{} on a large internal HT cohort and an external ADNI benchmark, with ablation, reconstruction, and blinded expert-review evidence; \ours{} achieves strong overall performance, including 94.1\% ACC and 95.4\% F1 on HT, and 90.28\% ACC and 89.03\% AUC on ADNI.
\end{itemize}

\section{Related Work}
\subsection{Longitudinal Multimodal Learning}
UniLMMV models missing multimodal views \cite{Che_AUnified_MICCAI2024}, LOMIA-T aggregates longitudinal images \cite{Sun_LOMIAT_MICCAI2024}, and missingness-aware prompts encode absent modalities \cite{Xu_Temporal_MICCAI2024}. These methods usually predict at observed or discretized times, and filled values often enter downstream attention without an explicit reliability distinction. \ours{} instead injects observation masks into attention through learnable confidence priors, retaining imputed context without treating it as equally reliable. This is relevant in HT because an unmeasured antibody may reflect limited testing rather than true negativity.

\subsection{Multimodal Fusion and Expert Routing}
Graph, low-rank, collaborative, cross-modal convolutional-attention, and time-aware fusion improve cross-modal interaction \cite{Rad_ThyGraph_MICCAI2024,MaDin_Longitudinal_MICCAI2025,Chen_2025_CVPR,chen2026multimodal,SusTob_AHolistic_MICCAI2025}. However, most optimize a static endpoint. MoE routing represents heterogeneous subpopulations \cite{shazeer2017outrageously}; in \ours{}, patient-conditioned experts capture antibody-driven, ultrasound-dominant, and stable courses, while FiLM \cite{perez2018film} adapts their dynamics to each patient. Trusted computing likewise highlights explicit group-level integrity management \cite{chen2025tpmc}; here, reliability is modeled at the level of observed and imputed clinical evidence rather than computing infrastructure.

\subsection{Continuous Disease Dynamics and Clinical Explanation}
Neural ODEs model irregular time series, and disease-trajectory methods extend them to neurodegeneration and imaging progression \cite{cho2025conditional,liu2025imageflownetforecastingmultiscaleimagelevel,JunWoo_DISCLOSE_MICCAI2025}. A single field can nevertheless average distinct disease courses. \ours{} combines ODE experts, reconstructs clinical markers at observed visits, and exposes velocity-based severity with input attribution rather than generating unverified raw images.

\begin{figure*}[t]
    \centering
    \includegraphics[width=0.9\textwidth]{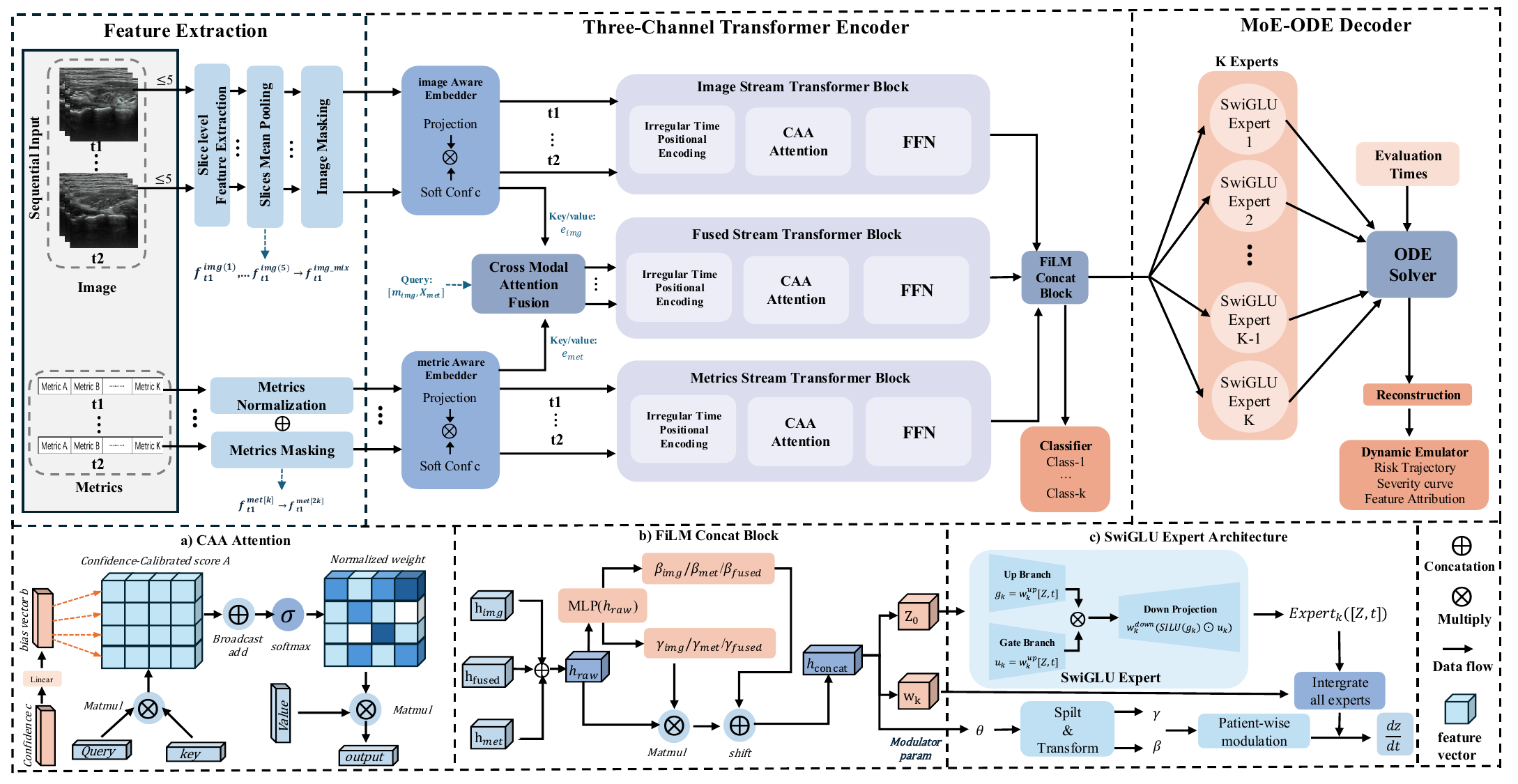}
    \caption{Overall architecture of \ours. The confidence-aware encoder processes ultrasound image features and clinical metrics through image, metric, and fused streams. CAA down-weights imputed inputs using learnable confidence priors. The patient representation conditions a FiLM-modulated MoE-ODE decoder that reconstructs clinical-marker trajectories and supports dynamic interpretation.}
    \label{fig:framework}
\end{figure*}

\section{Method}
\subsection{Problem Formulation}
For each patient, we observe a sparse longitudinal sequence
\begin{equation}
\mathcal{S}=\{(\bm{x}_{img}^{t},m_{img}^{t}),(\bm{x}_{met}^{t},\bm{m}_{met}^{t}),\Delta t\}_{t=1}^{T},
\end{equation}
where $\bm{x}_{img}^{t}\in\R^{1280}$ is an ultrasound feature extracted by an ImageNet-pretrained, frozen EfficientNetV2-S, $\bm{x}_{met}^{t}\in\R^{10}$ contains five markers and their masks, $m_{img}^{t}$ and $\bm{m}_{met}^{t}$ denote availability, and $\Delta t$ is the visit interval. From the full history, the classification branch predicts disease label $y$. In parallel, the ODE branch initializes a hidden state $\bm{z}_0\in\R^{64}$ and evolves it continuously; a clinical decoder maps $\bm{z}(t)$ back to observed biochemical trajectories. This separates the internal dynamic representation from the clinically grounded reconstruction target.

\subsection{Confidence-Aware Three-Channel Encoder}
\ours{} uses image, metric, and fused Transformer streams with mask-aware embeddings. For observation mask $m$, CAA defines
\begin{equation}
\bm{c}=m\bm{c}_{obs}+(1-m)\bm{c}_{imp},
\end{equation}
where $\bm{c}_{obs}$ and $\bm{c}_{imp}$ are learnable vectors for observed and imputed values. The attention logits are then biased by a learned projection of this confidence:
\begin{equation}
A_{CAA}=\operatorname{softmax}\left(\frac{QK^\top}{\sqrt{d_k}}+W_c\bm{c}+b_c\right).
\label{eq:caa}
\end{equation}
This formulation does not discard filled inputs. Instead, it learns when a median-filled marker is weakly informative and should be suppressed. The metric stream uses five marker masks corresponding to TSH, TPOAb, TgAb, FT3, and FT4; the image stream uses image availability; and the fused stream receives their joint reliability. Cross-attention aligns modalities using clinical values and image availability as queries and mask-aware image/metric embeddings as keys and values. Unlike standard cross-attention, the evidence balance therefore changes explicitly with observation status: when one modality is missing or unreliable, the other can guide fusion while the model retains the reason for that shift. Patient-level outputs $\bm{h}_{img}$, $\bm{h}_{met}$, and $\bm{h}_{fused}$ are combined by FiLM:
\begin{align}
\bm{h}_{concat}=\phi([&
\bm{\gamma}_{img}\odot\bm{h}_{img}+\bm{\beta}_{img}; \nonumber\\
&\bm{\gamma}_{met}\odot\bm{h}_{met}+\bm{\beta}_{met}; \nonumber\\
&\bm{\gamma}_{fused}\odot\bm{h}_{fused}+\bm{\beta}_{fused}]).
\end{align}
The result produces classification logits, $\bm{z}_0\in\R^{64}$, expert gates $w_k$, and ODE FiLM parameters $\theta$.

\subsection{Clinical-Metric Trajectory Reconstruction}
The reconstruction target is the five-marker vector
\begin{equation}
\bm{r}^{t_n}=[\operatorname{TSH},\operatorname{TPOAb},\operatorname{TgAb},\operatorname{FT3},\operatorname{FT4}]^{t_n}\in\R^{5},
\label{eq:metric_target}
\end{equation}
with mask $\bm{m}_{met}^{t_n}\in\{0,1\}^{5}$. The decoder predicts $\hat{\bm{r}}(t_n)=D_{met}(\bm{z}(t_n))$ at observed visit times, and reconstruction loss is applied only to measured markers. Ultrasound features remain diagnostic context for the multimodal encoder and explanation module, but are not synthesized by the dynamic branch. The resulting error metrics therefore refer directly to clinical variables rather than an abstract embedding.

\subsection{FiLM-Modulated MoE-ODE Decoder}
The decoder evolves $\bm{z}(t)$ using $K=4$ experts that receive $[\bm{z},t]$ and produce candidate velocity fields. Each expert uses a lightweight SwiGLU kernel:
\begin{equation}
\operatorname{Expert}_k(\bm{u})=W_{down,k}\left(\operatorname{SiLU}(W_{gate,k}\bm{u})\odot W_{up,k}\bm{u}\right),
\end{equation}
Patient-level gates $w_k$ combine the candidate fields. FiLM parameters $\theta$, generated from the patient representation, provide layer-specific scales and shifts:
\begin{equation}
\frac{d\bm{z}}{dt}\bigg|_{i}
=\bm{\gamma}^{(i)}\odot
\left[\sum_{k=1}^{K}w_k^{(i)}\operatorname{Expert}_k([\bm{z},t])\right]
+\bm{\beta}^{(i)}.
\label{eq:moeode}
\end{equation}
Starting from $\bm{z}_0$,
\begin{equation}
\bm{z}(t)=\bm{z}_0+\int_0^t f(\bm{z}(\tau),\tau;\theta,\bm{w})\,d\tau
=\operatorname{ODESolve}(\bm{z}_0,f,0,t),
\label{eq:odesolve}
\end{equation}
is solved by adaptive Runge--Kutta. $D_{met}$ maps $\bm{z}(t)$ to markers. Unlike a single ODE shared by the entire population, expert routing selects reusable progression patterns while FiLM adapts their velocities to each patient. To vectorize ODE evaluation, a batch shares an integration grid; each patient retains its own valid-visit and observation masks, so padded or imputed targets do not contribute to reconstruction loss.

\subsection{Dynamic Emulator Outputs}
The learned field supports three explanation outputs. First, it yields a risk trajectory at arbitrary time:
\begin{equation}
p_t=p(\operatorname{Abnormal}\mid t)=\operatorname{softmax}(W_r\bm{z}(t)+b_r).
\end{equation}
Second, the instantaneous velocity defines severity:
\begin{equation}
\mathcal{S}(t)=\left\|\frac{d\bm{z}}{dt}\right\|_2.
\label{eq:severity}
\end{equation}
A peak in $\mathcal{S}(t)$ indicates a rapid transition window. Third, Integrated Gradients attributes that peak to input features. For baseline $\bm{x}'$ and interpolation $\bm{x}(\alpha)=\bm{x}'+\alpha(\bm{x}-\bm{x}')$,
\begin{equation}
A_i=(x_i-x_i')\int_0^1\frac{\partial \mathcal{S}(t_{peak};\bm{x}(\alpha))}{\partial x_i}\,d\alpha.
\label{eq:ig}
\end{equation}
This links dynamic acceleration to specific markers and ultrasound evidence, such as an antibody surge, hormone shift, or structural deterioration.

\subsection{Training Objective}
The model is trained end to end with
\begin{equation}
\mathcal{L}_{total}=\mathcal{L}_{cls}+\alpha\mathcal{L}_{rec}+\beta\mathcal{L}_{bal}.
\label{eq:loss}
\end{equation}
$\mathcal{L}_{cls}$ is cross-entropy on the last valid visit, $\mathcal{L}_{rec}$ is mask-weighted Huber loss ($\delta=1$) on markers z-scored with training statistics, and $\mathcal{L}_{bal}=K\sum_k(\operatorname{mean}(w_k))^2$ prevents expert collapse. We set $\alpha=0.1$ and $\beta=0.01$; the metric mask ensures that imputed values are never used as reconstruction ground truth.

\begin{table*}[t]
\caption{Datasets and implementation settings. All splits are subject-level to avoid longitudinal leakage.}
\label{tab:setup}
\centering
\footnotesize
\begin{tabularx}{\textwidth}{lXX}
\toprule
Attribute & Internal HT cohort & External ADNI validation \\
\midrule
Task & Binary HT diagnosis (Normal vs. HT) & Three-class neurodegeneration classification (CN/MCI/AD) \\
Scale & $N>10{,}000$ patients; average 4 longitudinal visits & $N=1{,}387$ subjects from ADNI-1/GO/2/3 \\
Modalities & 2D thyroid ultrasound and five biochemical markers with masks & 3D T1-weighted MRI features and longitudinal clinical visits \\
Backbone & ImageNet-pretrained, frozen EfficientNetV2-S ultrasound feature extractor (1280-D) & MedicalNet feature extractor for MRI representation \\
Missingness & Median-filled values with explicit observation masks & Irregular visits handled by the same temporal interface \\
Split & 7:1.5:1.5 train/validation/test & 7:1.5:1.5 train/validation/test \\
Optimization & AdamW, learning rate $10^{-4}$, 5-epoch warm-up, cosine decay to $10^{-6}$, gradient clipping 1.0 & Same protocol as HT validation \\
Model size & \multicolumn{2}{c}{7.94M parameters; $K=4$ experts; $d_z=64$; 5 independent runs} \\
Runtime (single RTX 4090) & \multicolumn{2}{c}{train: 6.8 min/epoch (HT); inference: 18.4 ms/patient; NFE: 24} \\
\bottomrule
\end{tabularx}
\end{table*}

\section{Experiments}
\subsection{Datasets and Protocol}
Table~\ref{tab:setup} summarizes the internal HT cohort and ADNI \cite{Jack2008ADNI}; an external 422-case HT cohort supports qualitative analysis. The internal cohort contains over 10,000 patients, is 57\% Normal and 43\% HT, and has approximately four visits per patient. Each visit may contain ultrasound, five biochemical markers, observation masks, and time coordinates. ADNI uses MedicalNet features from 3D T1-weighted MRI and longitudinal clinical visits for CN/MCI/AD classification. Missing values use training-set medians with explicit masks, and all splits are subject-level to prevent visits from one patient crossing partitions.

Results are mean $\pm$ standard deviation over five matched seeds. Classification uses ACC, AUC, F1, Recall, and Precision; ADNI AUC is macro-averaged one-vs-rest. Reconstruction uses MAE, MSE, RMSE, and $R^2$ on observed targets. Two-sided paired $t$-tests, or Wilcoxon signed-rank tests for non-normal paired differences, compare \ours{} with every baseline. Holm--Bonferroni correction over these comparisons retains significance for most primary-metric comparisons ($p<0.05$).

\subsection{Baselines}
Classification baselines are ETHOS, UniLMMV, LOMIA-T, TAMME, and SCOPE. We retain their temporal or multimodal modules but provide the same available histories, timestamps, image features, and masks when supported. Only the task head is replaced with a binary HT or three-class ADNI classifier, and prediction is made at the last valid visit. Reconstruction baselines are DISCLOSE, SCOPE, ConDOR, and B-NODE; their temporal designs are retained with a masked regression head at observed times under identical splits and masks. HT targets are the five thyroid markers, whereas ADNI targets are its longitudinal clinical/cognitive variables, so reconstruction metrics are compared within each dataset rather than across diseases.

All methods use the same preprocessing statistics and subject-level partitions. Where a baseline does not natively accept one modality, its published encoder is preserved and the available modality representation is projected to the expected feature dimension. These adaptations avoid changing the core temporal mechanism being compared. Hyperparameters are selected on the validation set, and no test subject is used for model selection.

\begin{table*}[t]
\caption{Classification results on HT and ADNI. Best values are bold, second-best values are italicized. Values are mean $\pm$ standard deviation in \%;}
\label{tab:classification}
\centering
\scriptsize
\setlength{\tabcolsep}{3pt}
\renewcommand{\arraystretch}{1.08}
\begin{tabularx}{\textwidth}{lYYYYYYYYYY}
\toprule
 & \multicolumn{5}{c}{HT Dataset} & \multicolumn{5}{c}{ADNI Dataset} \\
\cmidrule(lr){2-6}\cmidrule(lr){7-11}
Model & ACC & AUC & F1 & Recall & Precision & ACC & AUC & F1 & Recall & Precision \\
\midrule
ETHOS \cite{renc2024zero} & 87.9$\pm$1.3 & 86.6$\pm$1.4 & 89.0$\pm$1.3 & 88.1$\pm$1.2 & 88.6$\pm$1.1 & 84.9$\pm$1.1 & 84.0$\pm$1.1 & 85.6$\pm$1.1 & 85.1$\pm$1.0 & 84.7$\pm$1.2 \\
UniLMMV \cite{Che_AUnified_MICCAI2024} & \second{91.9$\pm$1.1} & 89.4$\pm$1.0 & 90.3$\pm$1.1 & 91.7$\pm$1.0 & 90.8$\pm$1.2 & 80.8$\pm$1.1 & 83.7$\pm$1.0 & 81.6$\pm$1.1 & 81.2$\pm$1.1 & 82.0$\pm$1.0 \\
LOMIA-T \cite{Sun_LOMIAT_MICCAI2024} & 84.5$\pm$0.9 & \second{92.8$\pm$0.8} & 86.1$\pm$1.1 & 84.8$\pm$1.0 & 85.7$\pm$1.0 & 83.9$\pm$0.8 & 87.9$\pm$0.9 & 86.7$\pm$1.1 & 84.1$\pm$0.9 & 86.2$\pm$1.0 \\
TAMME \cite{SusTob_AHolistic_MICCAI2025} & 89.6$\pm$1.0 & \best{95.0$\pm$0.9} & \second{92.7$\pm$1.0} & 89.9$\pm$1.1 & 92.1$\pm$0.9 & 86.6$\pm$1.0 & \second{88.8$\pm$0.9} & \best{87.5$\pm$1.0} & 86.9$\pm$1.1 & 87.8$\pm$1.0 \\
SCOPE \cite{Hussain2024SCOPE} & 81.7$\pm$1.2 & 79.8$\pm$1.4 & 85.2$\pm$1.6 & 82.0$\pm$1.3 & 84.8$\pm$1.5 & \second{89.9$\pm$1.3} & 87.7$\pm$1.1 & 85.4$\pm$1.2 & 89.6$\pm$1.2 & 86.1$\pm$1.1 \\
\midrule
\ours{} (Ours) & \best{94.1$\pm$0.3} & 94.7$\pm$0.3 & \best{95.4$\pm$1.0} & \best{94.3$\pm$0.4} & \best{96.8$\pm$0.8} & \best{90.28$\pm$1.4} & \best{89.03$\pm$0.3} & \second{87.05$\pm$1.4} & \best{90.5$\pm$1.3} & \best{88.2$\pm$1.2} \\
\bottomrule
\end{tabularx}
\end{table*}

\begin{table*}[t]
\caption{Clinical-marker reconstruction results on HT and ADNI. Best values are bold, second-best values are italicized.}
\label{tab:reconstruction}
\centering
\scriptsize
\setlength{\tabcolsep}{3pt}
\renewcommand{\arraystretch}{1.08}
\begin{tabularx}{\textwidth}{l*{8}{>{\centering\arraybackslash}X}}
\toprule
 & \multicolumn{4}{c}{HT Dataset} & \multicolumn{4}{c}{ADNI Dataset} \\
\cmidrule(lr){2-5}\cmidrule(lr){6-9}
Model & MAE $\downarrow$ & MSE $\downarrow$ & RMSE $\downarrow$ & $R^2$ $\uparrow$ & MAE $\downarrow$ & MSE $\downarrow$ & RMSE $\downarrow$ & $R^2$ $\uparrow$ \\
\midrule
DISCLOSE\cite{JunWoo_DISCLOSE_MICCAI2025} & 0.2894 & 0.1816 & 0.4261 & 0.6824 & 0.2463 & 0.1364 & 0.3693 & 0.8126 \\
SCOPE\cite{Hussain2024SCOPE} & 0.3187 & 0.2249 & 0.4742 & 0.6419 & 0.3015 & 0.1976 & 0.4445 & 0.7014 \\
ConDOR\cite{cho2025conditional} & \second{0.2762} & \second{0.1684} & \second{0.4104} & \second{0.7048} & \second{0.2387} & \second{0.1289} & \second{0.3590} & \second{0.8341} \\
B-NODE\cite{aka2025balanced} & 0.3025 & 0.2037 & 0.4513 & 0.6635 & 0.2598 & 0.1485 & 0.3854 & 0.7893 \\
\midrule
\ours{} (Ours) & \best{0.2017} & \best{0.0943} & \best{0.3071} & \best{0.9417} & \best{0.2186} & \best{0.1082} & \best{0.3289} & \best{0.9195} \\
\bottomrule
\end{tabularx}
\end{table*}

\subsection{Classification Performance}
Table~\ref{tab:classification} shows that \ours{} achieves 94.1\% ACC and 95.4\% F1 on HT, improving over UniLMMV by 2.2 and 5.1 points, respectively. Removing neither missing cases nor incomplete visits is required. TAMME has higher HT AUC, but \ours{} gives the strongest ACC--F1 balance while additionally providing continuous reconstruction and explanation outputs. On ADNI, \ours{} attains the highest ACC and AUC. Because ADNI differs in anatomy, image backbone, and label space but shares sparse irregular follow-up, the result suggests that confidence-aware encoding and expert dynamics provide a reusable inductive bias rather than only fitting thyroid-specific marker distributions.

The complementary metrics are important under class imbalance: ACC reflects overall correctness, AUC measures ranking across thresholds, and F1 emphasizes positive-case precision and recall. We therefore avoid interpreting a single metric as uniformly dominant. Instead, the results show that \ours{} remains competitive across operating criteria while retaining its dynamic reconstruction branch.

\subsection{Clinical-Metric Reconstruction}
Table~\ref{tab:reconstruction} shows the lowest errors and highest $R^2$ for \ours{} on both datasets. On HT, its MAE, MSE, RMSE, and $R^2$ are 0.2017, 0.0943, 0.3071, and 0.9417; on ADNI they are 0.2186, 0.1082, 0.3289, and 0.9195. Gains over DISCLOSE, SCOPE, ConDOR, and B-NODE support patient-conditioned expert dynamics for sparse visits. DISCLOSE and ConDOR remain competitive on ADNI because they are designed for neurodegenerative trajectories, whereas SCOPE emphasizes longitudinal biomarker forecasting. By combining reliability-aware inputs with dynamic routing, \ours{} better adapts to patient-specific temporal patterns. ADNI reconstructs dataset-specific clinical/cognitive variables, not thyroid markers; values are therefore compared within, not across, datasets.

\subsection{Ablation Analysis}
Table~\ref{tab:ablation} defines Vanilla Attn. as replacing CAA with standard self-attention, w/o Masks as removing availability indicators, w/o FiLM as removing adaptive fusion, and w/o Recon. as removing marker reconstruction. All reduce F1. Removing the image stream is most harmful, confirming that ultrasound structure remains important when biochemical evidence is borderline or absent. Degradation without masks or CAA shows that the model benefits from knowing whether values were measured or filled; the FiLM and reconstruction drops support patient-level fusion and the auxiliary clinical objective.

\begin{figure}[t]
    \centering
    \includegraphics[width=\columnwidth]{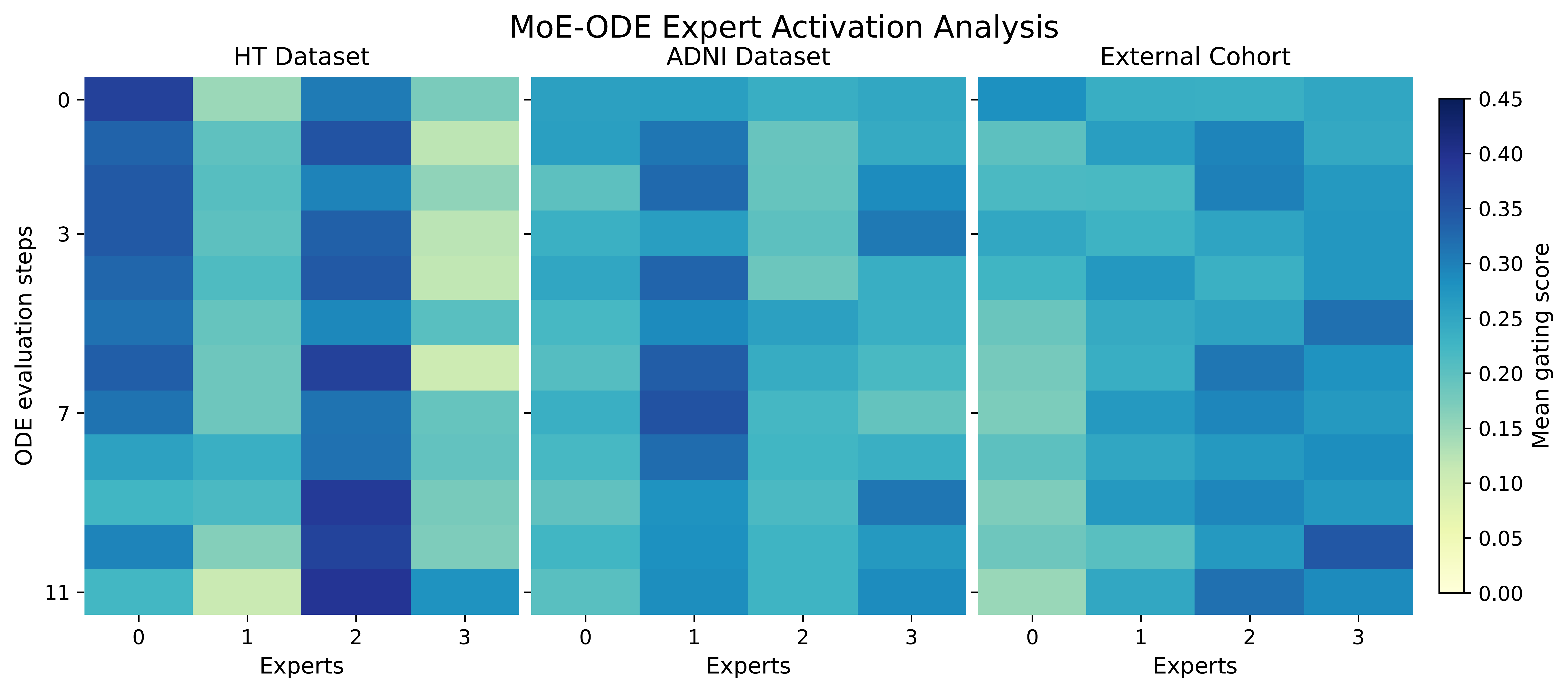}
    \caption{MoE-ODE expert activation analysis. Heatmaps show mean gating scores over ODE evaluation steps for four experts on HT, ADNI, and an external cohort. The non-uniform activation patterns indicate that the decoder routes different longitudinal dynamics through different experts instead of relying on one fixed ODE field.}
    \label{fig:expert_activation}
\end{figure}

For decoding, Single ODE removes the expert mixture, Fixed W keeps experts but removes input-dependent routing, w/o ODE-FiLM removes patient modulation, and w/o CAA supplies features without confidence-aware attention. Each worsens reconstruction, indicating that one population-level field is insufficient for heterogeneous HT courses. The $K=2$ result underfits progression patterns, whereas $K=8$ over-parameterizes sparse visits; the full model therefore uses $K=4$. Figure~\ref{fig:expert_activation} further shows non-uniform routing across datasets and ODE steps rather than reliance on one fixed expert.

\subsection{Computational Cost}
The adaptive solver adds overhead relative to purely discrete classifiers, but operates on a 64-dimensional state with four lightweight experts. As reported in Table~\ref{tab:setup}, the full model has 7.94M parameters, trains in approximately 6.8 minutes per epoch on one RTX 4090, and requires 18.4 ms per patient at inference with a mean number of function evaluations (NFE) of 24. Classification is less sensitive to the solver grid because its head uses the encoder representation; solver resolution mainly affects trajectory smoothness and marker reconstruction. Evaluating at observed visit times therefore provides a practical accuracy--efficiency balance.

\begin{table}[t]
\caption{Unified ablation study on the internal HT cohort. Classification rows report diagnostic performance; decoder rows report clinical-marker reconstruction.}
\label{tab:ablation}
\centering
\scriptsize
\setlength{\tabcolsep}{2.2pt}
\renewcommand{\arraystretch}{1.05}
\begin{tabularx}{\columnwidth}{>{\raggedright\arraybackslash}X*{5}{>{\centering\arraybackslash}X}}
\toprule
\multicolumn{6}{c}{Classification ablations} \\
\midrule
Removed component & Image & Vanilla Attn. & w/o Masks & w/o FiLM & w/o Recon. \\
\midrule
ACC (\%) & 86.69 & 92.82 & 91.74 & 89.93 & 91.12 \\
F1 (\%) & 82.21 & 88.75 & 91.63 & 89.89 & 91.08 \\
$\Delta$ F1 & -11.33 & -5.30 & -2.42 & -4.16 & -2.97 \\
\midrule
\multicolumn{6}{c}{Dynamic decoder ablations} \\
\midrule
Changed component & Single ODE & w/o ODE-FiLM & Fixed W & $K=2/8$ & w/o CAA \\
\midrule
MAE $\downarrow$ & 0.4606 & 0.3769 & 0.3704 & 0.36/0.49 & 0.3482 \\
RMSE $\downarrow$ & 0.6912 & 0.6825 & 0.5103 & 0.50/0.57 & 0.4865 \\
$R^2$ $\uparrow$ & 0.3523 & 0.5306 & 0.5332 & 0.53/0.27 & 0.7876 \\
\bottomrule
\end{tabularx}
\end{table}

\begin{table}[t]
\caption{Blinded clinical review on 422 stratified real HT/non-HT cases. Agreement is reported against endocrinologist review.}
\label{tab:clinical}
\centering
\scriptsize
\setlength{\tabcolsep}{6pt} 
\begin{tabularx}{\columnwidth}{>{\centering\arraybackslash}c *{3}{>{\centering\arraybackslash}X}}
\toprule
Comparison & Cases & Agree. & $\kappa$ \\
\midrule
\ours{} vs. Endo-1 & 422 & \best{92.2$\pm$1.4} & \best{0.88} \\
\ours{} vs. Endo-2 & 422 & 89.7$\pm$1.8 & 0.85 \\
UniLMMV vs. Endo-1 & 422 & 88.3$\pm$1.9 & 0.81 \\
Endo-1 vs. Endo-2 & 422 & 95.8 & 0.96 \\
\bottomrule
\end{tabularx}
\end{table}

\begin{figure*}[t]
    \centering
    \includegraphics[width=0.9\textwidth]{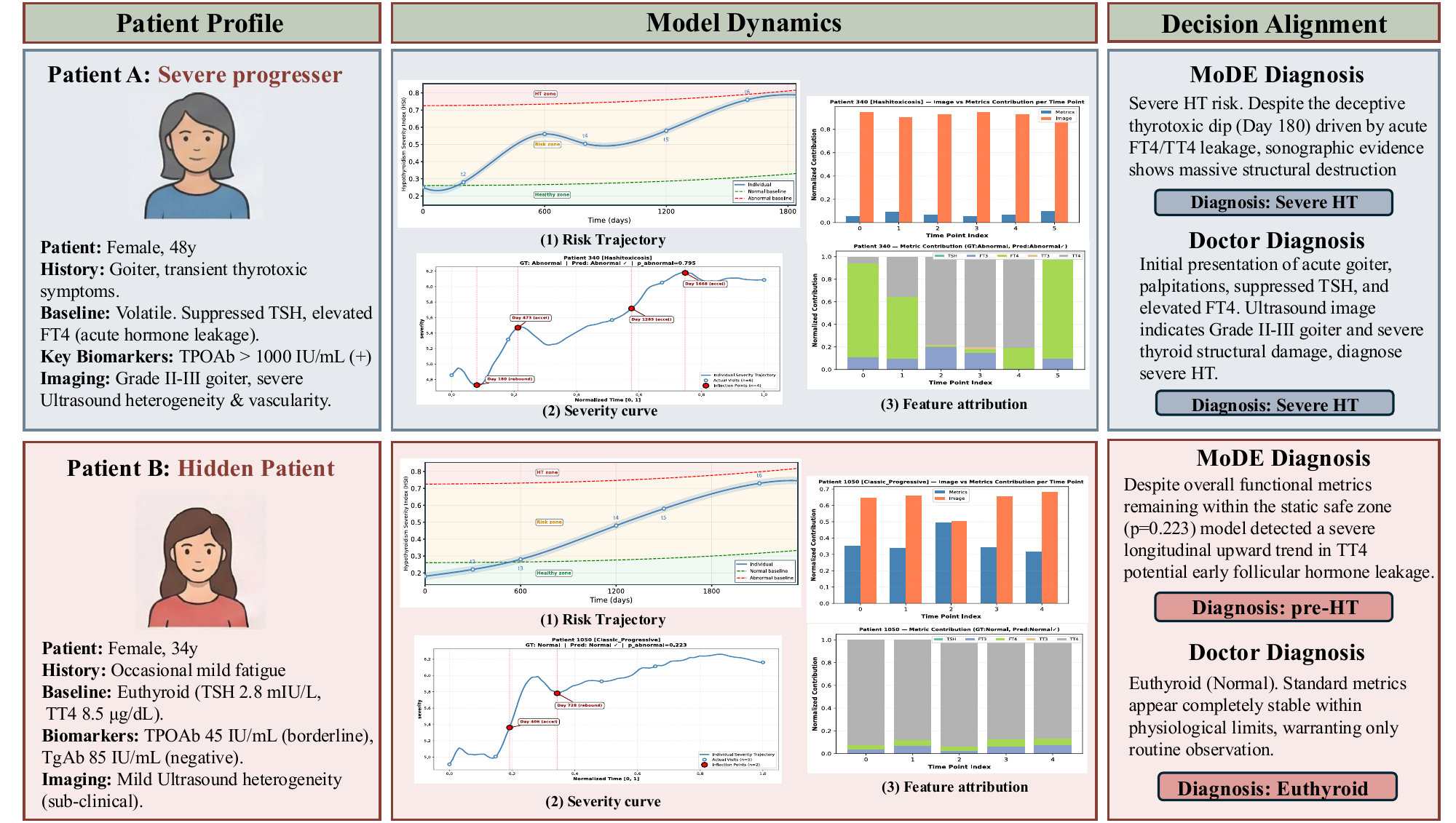}
    \caption{Clinical examples. Patient A shows imaging resolving discordant hormone evidence; Patient B shows marker trends and severity peaks flagging subclinical progression.}
    \label{fig:clinical}
\end{figure*}

\section{Clinical Interpretability}
\subsection{Dynamic Emulator in Expert Review}
Three thyroid specialists from Grade-A tertiary hospitals independently reviewed 422 stratified HT/non-HT cases while blinded to model outputs and one another. Table~\ref{tab:clinical} reports 92.2\% agreement and $\kappa=0.88$ with the primary specialist, versus inter-expert $\kappa=0.96$. This indicates compatibility with specialist review, not superiority or replacement of clinical judgment. Risk curves include 95\% confidence intervals across repeated runs; these reflect run-level variation rather than calibrated patient-level prognostic uncertainty.

\subsection{Representative Cases}
In Fig.~\ref{fig:clinical}, Patient A has suppressed TSH and elevated FT4, but ultrasound shows progressive enlargement and diffuse structural damage consistent with severe HT. \ours{} shifts reliance toward imaging and exposes this choice through attribution. Patient B has near-normal snapshots but a rising and later rebounding trajectory; severity peaks and marker attribution flag acceleration before later symptoms. Probability therefore indicates the likely label, severity when change is fastest, and attribution what drives it.

\section{Discussion}
\subsection{Clinical Meaning of Dynamic Reconstruction}
Reconstructing TSH, TPOAb, TgAb, FT3, and FT4 anchors the ODE state to variables clinicians inspect rather than an abstract auxiliary target. It complements classification by preserving how biochemical evidence evolves between sparse visits and makes reconstruction errors traceable to marker dynamics. This branch constrains the representation using recorded measurements; it is not autonomous laboratory forecasting, and clinical action still requires examination, laboratory confirmation, and physician judgment.

\subsection{From Sparse Visits to Clinical Decision Support}
CAA distinguishes observed from imputed evidence, while the FiLM-modulated MoE-ODE models patient-specific progression instead of one population-average field. The Dynamic Emulator maps these dynamics to risk, severity, and attribution for targeted review of marker shifts, structural deterioration, or treatment changes. Deployment should present masks, reconstructed markers, and attribution together, especially after long follow-up gaps. \ours{} organizes evidence for clinician review rather than performing autonomous diagnosis.

\subsection{Limitations and Future works}
Validation is retrospective and covers few diseases; expert agreement and representative cases do not establish downstream clinical benefit. The shared integration grid trades patient-specific solver flexibility for efficiency, and frozen image backbones may limit site adaptation. Integrated Gradients indicates model sensitivity rather than causality, while smooth ODE trajectories can obscure uncertainty across long gaps. Prospective multi-center evaluation should therefore assess calibration, subgroup and acquisition shifts, individualized grids, and clinician interaction while displaying visit density, masks, and uncertainty with risk and severity.

\section{Conclusion}
We presented \ours, an interpretable multimodal dynamic emulator for sparse HT histories. Confidence-aware encoding and FiLM-modulated MoE-ODE dynamics reconstruct clinical-marker trajectories and adapt to heterogeneous progression. Results on HT and ADNI, ablations, and blinded expert review support its potential for interpretable decision support, subject to prospective validation.

\section*{Acknowledgment}
This work was supported in part by the Natural Science Foundation of Guangdong Province under Grant 2024A1515011502 and in part by the Special Fund for Scientific and Technological Research on Traditional Chinese Medicine of Guangdong Provincial Hospital of Chinese Medicine under Grant YN2024MS029. The authors sincerely thank Wenchao Jiang for his valuable guidance throughout this work.

\balance
\bibliographystyle{ieeetr}
\bibliography{Reference_sorted}

\end{document}